\documentclass[conference]{IEEEtran}
\usepackage[T1]{fontenc}
\usepackage{graphicx}
\usepackage{booktabs}
\usepackage{array}
\usepackage{amsmath}
\usepackage{url}
\usepackage{xcolor}
\usepackage{tikz}
\usetikzlibrary{positioning,arrows.meta,calc}
\usepackage[hidelinks]{hyperref}

\begin{document}

\title{Person Detection from a GenX320 Event Camera on a Cortex-M7: In-Sensor Processing and Event-Driven Execution}

\author{
\IEEEauthorblockN{
Pratik Phadte\IEEEauthorrefmark{1}, %
Pierluigi Gatt\IEEEauthorrefmark{1}, %
Bas Reterink\IEEEauthorrefmark{1}, %
Mustafa Canitez\IEEEauthorrefmark{1}, %
Cristian Angheluș\IEEEauthorrefmark{1}, \\%
Cezar Vintea\IEEEauthorrefmark{1}, %
Emil Adam\IEEEauthorrefmark{1}, %
Daniel Nicoară\IEEEauthorrefmark{1}, %
Pelin Durukan\IEEEauthorrefmark{1}, %
Istiaq Ahmed Anik\IEEEauthorrefmark{1}, %
Sameed Sohail\IEEEauthorrefmark{1},\\ %
Marco Ottavi\IEEEauthorrefmark{1}, %
Guangzhi Tang\IEEEauthorrefmark{2}, %
Amirreza Yousefzadeh\IEEEauthorrefmark{1}}

\IEEEauthorblockA{\IEEEauthorrefmark{2}Maastricht University, Maastricht, The Netherlands}
\IEEEauthorblockA{\IEEEauthorrefmark{1}University of Twente, Enschede, The Netherlands}

}

\maketitle

\begin{abstract}
Always-on person detection requires a sensor and a low-power processor. An event camera reports only the pixels that change brightness, and a microcontroller can read the Prophesee GenX320 directly. We used the GenX320 sensor and an STM32F746 (Cortex-M7, 216\,MHz) to detect people live and update its results 3.5 times per second. No dataset existed for this sensor. We therefore showed annotated videos on a monitor in front of the sensor and mapped their boxes onto the recorded events. The resulting dataset, N-People, has 172\,k labeled event images. Using event-driven execution with trained thresholds, a run took 26\% less time while maintaining the same accuracy. We compared accuracy against the runtime and energy for input sizes from 96 to 224 pixels. When nothing moved, the sleeping core and the sensor's activity map lowered the measured power of the whole board from 1.65\,W to 1.26\,W. The dataset, the firmware, and all tools are public.
\end{abstract}

\section{Introduction}

Detecting people is a basic task for always-on cameras at the edge. Such a camera can potentially work at low power, since most of the time nothing happens in front of it. An event camera suits this task. It reports changes in its pixel brightness as events and sends no frames \cite{gallego2022survey}, so a still scene produces almost no data. The Prophesee GenX320 \cite{prophesee_genx320} is an event sensor with 320$\times$320 pixels and a power of a few milliwatts. It sends its events over a parallel interface that a microcontroller's camera interface can read, and it has processing blocks on the sensor \cite{prophesee_genx320,prophesee_kit}.

\begin{figure}[t]
\centering
\includegraphics[height=0.99\columnwidth]{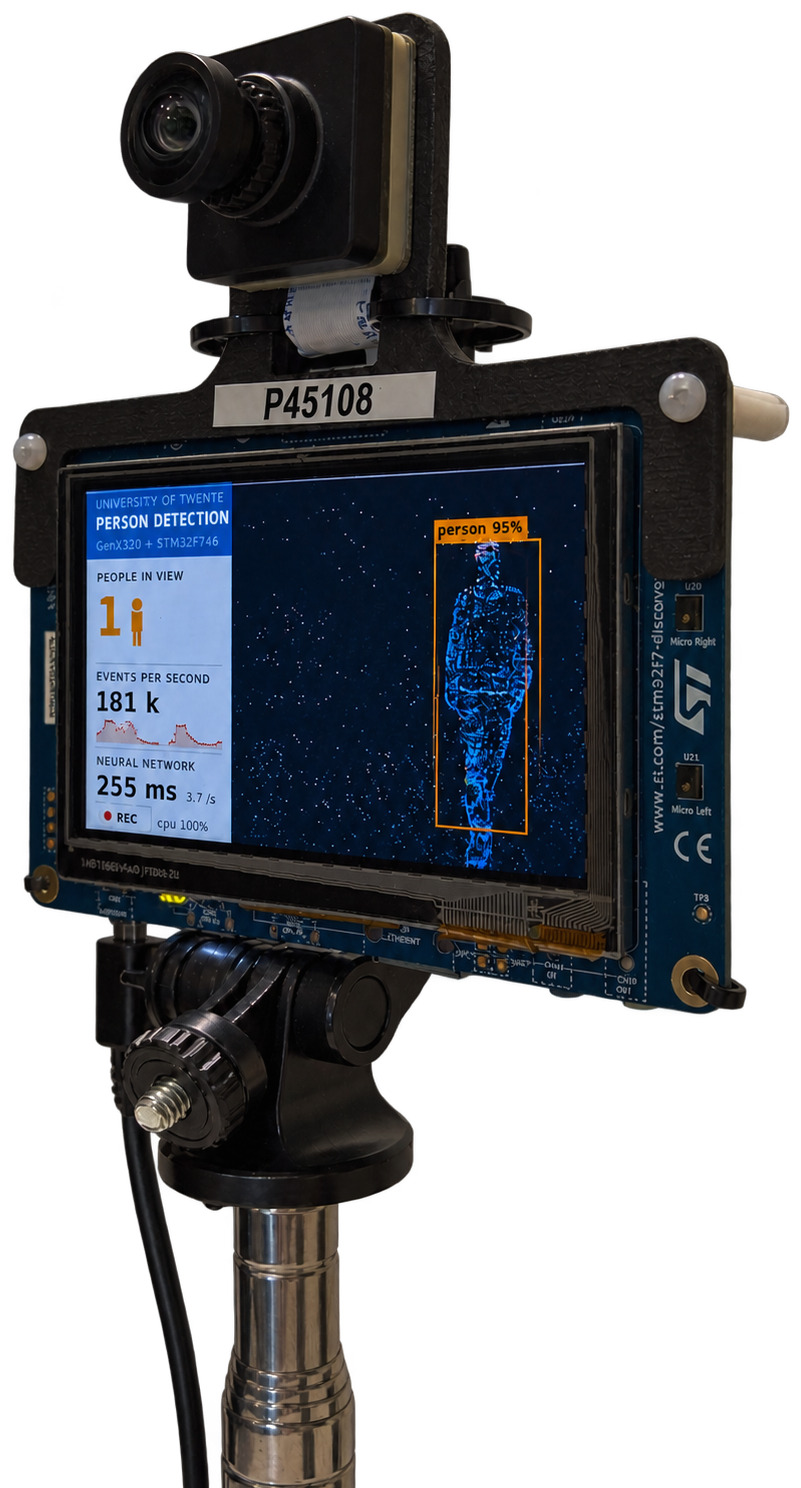}
\caption{A GenX320 sensor on an STM32F746G-DISCO board. The board decodes the events, runs the detector, and shows the boxes, the number of people, and the event rate on its display.}
\label{fig:board}
\end{figure}

Detectors for event cameras mostly run on GPUs \cite{perot2020mpx,gehrig2023rvt}. Detectors and person-presence benchmarks for microcontrollers exist, but they take frames from a conventional camera \cite{moosmann2023tinyissimo,deutel2024microyolo,lin2020mcunet,lin2021mcunetv2,chowdhery2019vww,banbury2021mlperftiny}. Event cameras were read by microcontrollers before. eDVS used small microcontrollers to balance a pencil, without a learned detector \cite{conradt2009edvs}. Bisulco et al. \cite{bisulco2020nearchip} detected whether a person was present using a small binary network on an STM32F4, with an FPGA filtering the events. Moosmann et al. \cite{moosmann2026iotnode} used a GenX320 to wake a node, and the detector of this node runs on RGB images on a GAP9 processor. OpenMV cameras also read the GenX320 \cite{openmv_genx320}.

Neuromorphic processors are built for events, but they are custom chips. Speck integrates an event sensor and a spiking processor on a single chip. Yao et al. \cite{yao2024speck} used it for classification, and Caccavella et al. \cite{caccavella2024face} detected faces in recorded events with it at about 20\,mW. The SNE accelerator \cite{dimauro2022sne}, which is part of the Kraken chip \cite{dimauro2022kraken}, computes only where events are. SENECA \cite{xu2024seneca} and Loihi~2 \cite{gamage2026loihi2} ran detectors on recorded events.

Three things are missing for a person detector on this sensor and board. First, a new sensor such as the GenX320 has no labeled data. The event datasets with people were recorded with other sensors, from cars \cite{detournemire2020gen1,perot2020mpx}, with a hand-held camera for robotics \cite{boretti2023pedro} and from static cameras \cite{miao2019dvspedestrian,verma2024etram}. Second, microcontroller software does not exploit the sparsity of the event image. TensorFlow Lite Micro \cite{david2021tflm} with the CMSIS-NN kernels \cite{lai2018cmsisnn} computes every pixel of every layer, also where the image is empty. Methods that skip unchanged inputs exist for video and for event data, but they take the previous input as the reference and keep state between inputs \cite{cavigelli2017cbinfer,parger2022deltacnn,messikommer2020asynet, yousefzadeh2022delta}. Third, to our knowledge, no work reports a box detector, its time, and its energy together for an event camera that is read directly by a commodity microcontroller.

This work presents a live-person detector based on a GenX320 and an STM32F746 board (Fig.~\ref{fig:board}). The main contributions are as follows:
\begin{itemize}
\item We built a demonstrator in which a Cortex-M7 reads the GenX320, runs a detector with 283\,k parameters, and displays the people boxes 3.5 times per second. When nothing moves, the sensor counts the events itself and wakes the system (Section~\ref{sec:system}).
\item We recorded N-People, a labeled dataset for this sensor, by showing annotated videos on a monitor in front of it. We defined a single accuracy metric, N-People AP50 (Section~\ref{sec:dataset}).
\item We introduced event-driven execution. The first layers of the network compute only where the event image has changed. Trained thresholds then trade accuracy for time (Section~\ref{sec:exec}).
\item We measured the time for each layer on the board and the overall board power, and we compared accuracy against time and energy for input sizes from 96 to 224 pixels (Section~\ref{sec:results}).
\item We released the dataset, the firmware, the trained networks, and all tools.
\end{itemize}
In the rest of this paper, we first describe the system, the dataset, event-driven execution, and the measurement method, then present the results and compare our system with related systems, and end with the limitations.

\section{Architecture and Method}

\subsection{Sensor, Processor and In-Sensor Processing}
\label{sec:system}

The GenX320 is an event sensor with 320$\times$320 pixels \cite{prophesee_genx320}. A pixel sends an ON event when it gets brighter and an OFF event when it gets darker. The sensor also has its own processing blocks (in-sensor processing). The event rate controller drops events evenly above a programmed rate, which we set to 500\,kev/s (500 events per millisecond). The anti-flicker filter removes lamp flicker. The activity map counts the events in a 4$\times$4 grid of regions without sending them.

The board is an STM32F746G-DISCO. Its microcontroller has a Cortex-M7 core at 216\,MHz, 320\,KB of SRAM and 1\,MB of flash. The board adds 8\,MB of external SDRAM, a display and a microSD slot.

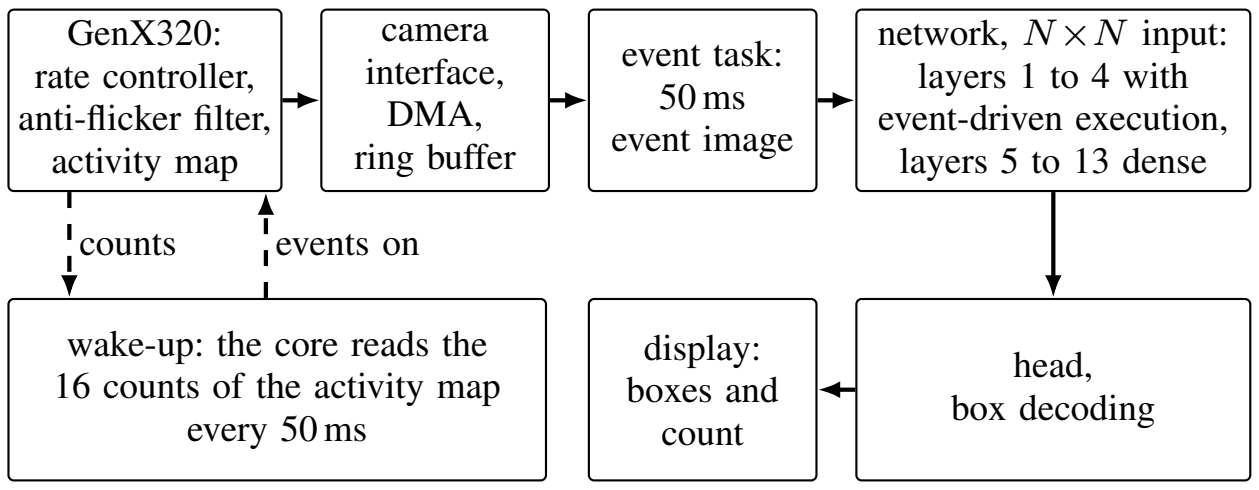
\begin{figure}[t]
\centering
\begin{tikzpicture}[font=\scriptsize, node distance=7mm and 2.5mm,
  box/.style={draw, rounded corners=1pt, align=center, inner sep=1.5pt, minimum height=12mm, text width=#1},
  arr/.style={-{Latex[length=1.5mm]}, thick},
  wake/.style={-{Latex[length=1.5mm]}, thick, dashed}]
\node[box=17mm] (sensor) {GenX320:\\rate controller,\\anti-flicker filter,\\activity map};
\node[box=14mm, right=of sensor] (dma) {camera\\interface,\\DMA,\\ring buffer};
\node[box=14mm, right=of dma] (task) {event task:\\50\,ms\\event image};
\node[box=25mm, right=of task] (nn) {network, $N{\times}N$ input:\\layers 1 to 4 with\\event-driven execution,\\layers 5 to 13 dense};
\node[box=25mm, below=of nn] (head) {head,\\box decoding};
\node[box=14mm, left=of head] (lcd) {display:\\boxes and\\count};
\node[box=34.5mm, anchor=north west] (wake) at ([yshift=-7mm]sensor.south west) {wake-up: the core reads the\\16 counts of the activity map\\every 50\,ms};
\draw[arr] (sensor) -- (dma); \draw[arr] (dma) -- (task); \draw[arr] (task) -- (nn);
\draw[arr] (nn) -- (head); \draw[arr] (head) -- (lcd);
\draw[wake] ([xshift=-5mm]sensor.south) -- ([xshift=-5mm]sensor.south |- wake.north) node[midway, right, inner sep=1.5pt] {counts};
\draw[wake] ([xshift=8mm]sensor.south |- wake.north) -- ([xshift=8mm]sensor.south) node[midway, right, inner sep=1.5pt] {events on};
\end{tikzpicture}
\caption{Data path of the embedded system. The solid arrows carry the events, the event images, and the boxes. The dashed arrows are the wake-up path. After 3\,s without motion, the sensor only counts events within the 16 regions of its activity map, and the firmware switches the events back on when the count jumps.}
\label{fig:block}
\end{figure}

\begin{figure*}[t]
\centering
{\footnotesize
\makebox[0.3627\textwidth]{source frame and the crop (green)}\hspace{0.0085\textwidth}%
\makebox[0.2039\textwidth]{the crop on the screen}\hspace{0.0085\textwidth}%
\makebox[0.2039\textwidth]{event image from the sensor}\hspace{0.0085\textwidth}%
\makebox[0.2039\textwidth]{simulated event image}}\\[1pt]
\includegraphics[width=\textwidth, trim=0 0 0 14.4pt, clip]{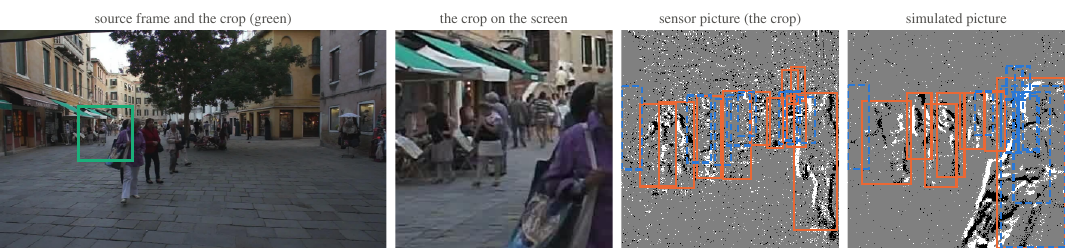}
\caption{The same moment of MOT17-02 in 4 forms: the source frame with the crop that is shown (green), the crop on the screen, the 50\,ms event image from the sensor with the mapped labels, and the simulated event image of the same crop. Orange boxes are people. Dashed blue boxes indicate labels to ignore because they contain fewer than 20 events.}
\label{fig:pair}
\end{figure*}

Fig.~\ref{fig:block} shows the data path. The events of the sensor go through the camera interface of the microcontroller and DMA into a ring buffer. An event task decodes them into the \emph{event image} of a 50\,ms window. Each pixel in the event image has one of 3 states: gray if it had no event, white if its last event was ON, and black if its last event was OFF. The image does not count the events. A pixel with an event is an \emph{active pixel}. Images of events within a time window are a common input for convolutional networks \cite{maqueda2018steering,gallego2022survey}, and this form incurs one byte of write per event. The event image is scaled to the network's input, which has $N{\times}N$ pixels, using nearest-neighbor sampling.

When nothing moves, the sensor enters a low-power mode. In this mode, it stops sending events and only counts them within the few regions on its activity map (inside the sensor), then sends the counts to the core. The core reads the counts every 50\,ms and sleeps in between. When one region clearly exceeds its recent average, the firmware switches the events back on. We tested this wake-up with a video that started on a still, black monitor in front of the sensor. The events occurred 65 to 113\,ms after the first active video frame, and the first box appeared on the display after about 0.5\,s. The still screen never woke the system.

\subsection{Dataset Recording and What Accuracy Means}
\label{sec:dataset}

\begin{table}[t]
\centering\footnotesize
\caption{The recordings of N-People, with the number of passes in parentheses. Boxes are labels with at least 20 pixels that hold an event. Src fps is the frame rate of the source video (14 to 30\,fps), and 60\,fps is the interpolated replay. Histogram frames are images of event counts that the sensor builds itself.}
\label{tab:dataset}
\setlength{\tabcolsep}{3pt}
\begin{tabular}{@{}lrrr@{}}
\toprule
Part (passes) & Segm. & Images & Boxes \\
\midrule
MOT17 full view, src fps (4) & 76 & 15.6\,k & 123\,k \\
\quad same scenes, histogram frames (1) & 19 & 1.6\,k & 16\,k \\
MOT17 full view, src fps, lit, 2nd monitor (8) & 152 & 31.0\,k & 257\,k \\
MOT17 zoomed, src fps, dark (9) & 171 & 34.6\,k & 201\,k \\
MOT17 zoomed, 60\,fps, dark (6) & 114 & 23.3\,k & 129\,k \\
MOT17 zoomed, 60\,fps, lit (6) & 114 & 22.6\,k & 126\,k \\
PersonPath22 zoomed, 60\,fps (1) & 180 & 38.4\,k & 353\,k \\
Room, one person, 11 scenes & 11 & 4.6\,k & 2.9\,k \\
\midrule
Total: 2.4\,h, 2.9\,G events & 837 & 172\,k & 1.21\,M \\
\bottomrule
\end{tabular}
\end{table}

No labeled data existed for the GenX320. We therefore recorded a dataset, N-People, by showing annotated videos on a monitor in front of the sensor. Recording a monitor is a well-known way to convert labeled images into labeled events to automatically build a dataset. \cite{orchard2015nmnist,li2017cifar10dvs,hu2016dvsbench,kim2021nimagenet}.

A 24-inch monitor stood in front of the board, and the sensor saw a square of about 250\,mm of the screen. The monitor showed videos from MOT17 \cite{milan2016mot16,dendorfer2021motchallenge} and PersonPath22 \cite{shuai2022personpath22}, which come with boxes around the people. To accurately map the ground-truth bounding boxes, a pattern of blinking squares provided the homography that maps points on the monitor to the sensor image, with a median corner error of 1 to 2 pixels. To align time, a small white square blinked once per second inside the view. The labeling tool found its events and synchronized the sensor to the PC, with a residual of 4 to 10\,ms.

In full-view passes, the monitor displayed the entire video frame. In the zoomed passes, it showed a square crop of each 10s segment. A pass replays all segments of a single part of the dataset once under a single condition. The passes cover the full view and zoomed crops, the source frame rate and 60\,fps, a dark and a lit room, and 2 monitors. Table~\ref{tab:dataset} lists them. N-People has 19 segments from the 7 MOT17 training videos across 34 passes, and one 10\,s window from each of the 180 PersonPath22 videos. It also has 11 scripted room scenes with one person in front of the sensor and no monitor. In total, it has 172\,k labeled event images.

Each source box is mapped into every event image through the homography and the time fit (Fig.~\ref{fig:pair}). A person who stands still produces no events, so a box becomes a label only if at least 20 of its pixels hold an event. Reflections, crowds, people in vehicles, and hardly visible people, as annotated in the sources, are ignored regions. They count neither as targets nor as false alarms. People smaller than 12\% of the image height are ignored in the evaluation.

\begin{figure}[t]
\centering
\includegraphics[width=\columnwidth]{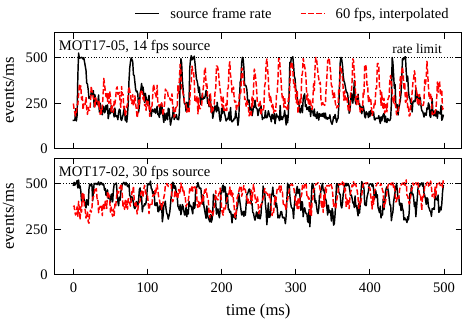}
\caption{Events per millisecond of the same videos, replayed at their own frame rate and at 60\,fps with interpolation. At the source frame rate, each frame change causes the event rate to jump. At 60\,fps, only the smaller pulsing of the refresh of the monitor remains. The dotted line is the limit of the event rate controller.}
\label{fig:pulse}
\end{figure}

A monitor displays a video as a series of still frames. At a source frame rate of 14 to 30 fps, a significant part of the picture changes with each new frame. The sensor then gets a burst of events at every frame change (Fig.~\ref{fig:pulse}). To avoid this, we also played every video at 60 fps. We made the extra frames using motion-compensated interpolation, so each frame differs only slightly from the previous one. The bursts then became smaller.

\begin{figure*}[t]
\centering
\includegraphics[width=\textwidth]{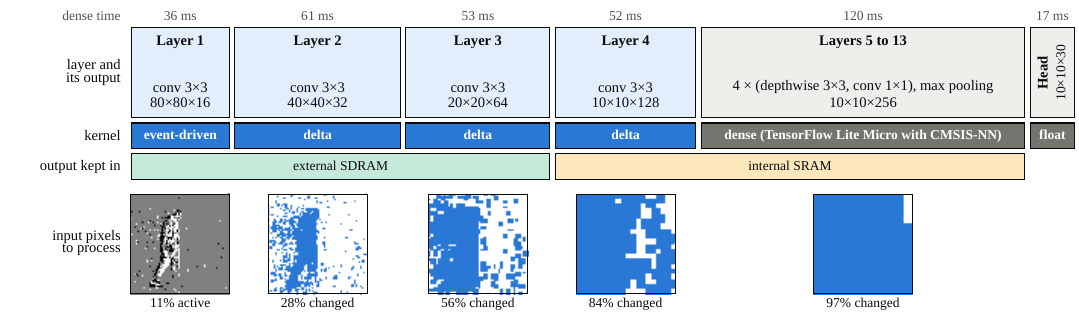}
\caption{The network for an input of 160$\times$160 pixels. The width of each block is the layer's time in the dense baseline, where each layer computes every pixel (top row). The row "kernel" shows how each layer runs in event-driven execution. Layers 5 to 13 stay dense in both. The next row gives the memory that holds the output of each layer. The images at the bottom show the input pixels that a layer has to process for one event image of a room recording with a person: the active pixels for layer 1, and the changed pixels (blue) for the deeper layers. The percentages belong to this image. Fig. \ref{fig:layers} gives the time of each layer in event-driven execution.}
\label{fig:network}
\end{figure*}

N-People also includes simulated recordings. Simulators generate events from rendered scenes or videos without sensors \cite{rebecq2018esim,hu2021v2e,gehrig2020video2events}. We used a simulator in the style of ESIM \cite{rebecq2018esim} on the same video frames, with the same boxes. This gave 140\,k labeled event images from the training videos.

The test sets are held out by source video. They consist of the videos MOT17-09 and MOT17-11 in every pass and the 54 windows from the PersonPath22 test split with reliable timing. The validation set has 10 PersonPath22 training videos. The int8 calibration uses training images only, and no test data is used for any choice.

We measured accuracy with one number. There are 4 test sets: MOT17-09 and MOT17-11 in full view at the source frame rate, zoomed at the source frame rate, and zoomed at 60\,fps, as well as the 54 PersonPath22 test windows. Together, they have 31,782 event images. AP50 is the average precision of the boxes, where a box is correct if its intersection over union with a label is at least 0.5 \cite{lin2014coco}. It lies between 0 and 1, and the higher, the better. We computed AP50 for each test set on a PC using the ignore rules above, with the same int8 files that run on the board. \emph{N-People AP50} is the mean of the 4 values. It is the one accuracy number of this paper.

N-People is published on 4TU.ResearchData\footnote{doi:10.4121/e9e04333-cc28-4bfe-9079-7bb252203b02} under CC BY-NC-SA 4.0. The firmware, the trained networks, and all tools are on GitHub\footnote{\url{https://github.com/cognimachina/genx320-person-detection}}.

\subsection{Event-Driven Execution and the Baseline}
\label{sec:exec}

The network is YOLO-LC v1 from the STMicroelectronics (ST) model zoo \cite{st_modelzoo}. It is a single-shot person detector with 283\,k parameters, pretrained on COCO \cite{lin2014coco}. For an input of $N{\times}N$ pixels, it predicts 5 boxes for each cell of a grid of $N/16{\times}N/16$ cells. We fine-tuned it on N-People and quantized it to int8. Fig.~\ref{fig:network} shows the network for an input of 160$\times$160 pixels. Layers 1 to 4 are 3$\times$3 convolutions with stride 2 and ReLU. Layers 5 to 13 work on the 10$\times$10 grid. There are 4 pairs of depthwise 3$\times$3 and 1$\times$1 convolutions, and one max pooling layer. The head is a 1$\times$1 convolution that gives 30 values per cell. The outputs of layers 1 to 3 are kept in the external SDRAM. The output of layer 4 and the working memory of layers 5 to 13 are stored in internal SRAM, and the weights are stored in flash.

The head has 2 versions. With the \emph{int8 head}, the whole network is in int8. With the \emph{float head}, the body is in int8, and the head is computed in single precision on the floating-point unit. The float head exists because a single int8 scale must serve 30 outputs with very different ranges: positions, sizes, and scores.

The \emph{dense baseline} is the whole network run by TensorFlow Lite Micro \cite{david2021tflm} with the CMSIS-NN kernels \cite{lai2018cmsisnn}, in int8. A kernel is the routine that computes a layer. CMSIS-NN uses the SIMD instructions of the Cortex-M7. The Cortex-M7's SIMD packs lanes into 4 lanes of 8 bits for addition and subtraction, or 2 lanes of 16 bits for multiply-accumulate.

Event-driven execution means that layers 1 to 4 compute only where the image changed. It starts from the \emph{empty image}, which is an event image without any event. For the empty image, every output of layer 1 has the same known value per channel. The event-driven first layer starts every output from this value and adds the contribution of each active pixel. An active pixel reaches at most 2$\times$2 outputs, so it costs 64 multiply-accumulates (4 outputs $\times$ 16 channels).

The delta layers 2 to 4 use the same idea one level deeper. A convolution is linear before its requantization. Let $x$ be the input of a layer and $x^{0}$ its input for the empty image. The accumulator of an output is then
\begin{equation}
a(x) = a(x^{0}) + \sum_{i} w_{i}\,(x_{i} - x^{0}_{i}),
\label{eq:delta}
\end{equation}
where $i$ runs over the inputs in the 3$\times$3 window of the output and $w_{i}$ are the weights. An input pixel of a layer is a \emph{changed pixel} if any of its channels differs from its value for the empty image. The delta kernel starts every output from $a(x^{0})$, which is a constant of the network, and adds only the contributions of the changed pixels in its window. An output with no changed pixels in its window is the output for the empty image and incurs no multiplication. The delta kernel uses the same SIMD instruction as CMSIS-NN. Two neighboring outputs share each loaded weight word, and the differences are computed once per input row.

Earlier work also skipped unchanged inputs. CBinfer \cite{cavigelli2017cbinfer} and DeltaCNN \cite{parger2022deltacnn} compare each video frame with the previous one and compute only what changed, and asynchronous sparse convolutions \cite{messikommer2020asynet} update a network only where new events arrive. In our kernels, the reference is the empty image and not the previous image. The kernels therefore keep no state between images, and every image is computed exactly. Moreover, the kernels run on a microcontroller, and the delta kernel uses its SIMD instructions.

\begin{figure}[t]
\centering
\includegraphics[width=\columnwidth]{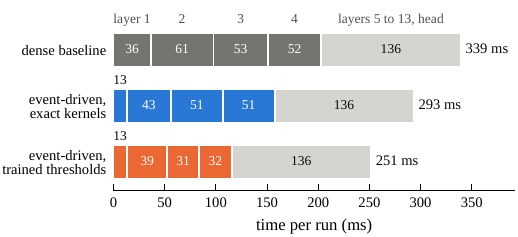}
\caption{Time per layer of a run at 160\,px with the float head, as the mean over the timing sample. The numbers in the bars are milliseconds. The exact kernels give the same output as the dense baseline. The network with trained thresholds ($\lambda = 0.01$) has the same accuracy.}
\label{fig:layers}
\end{figure}

Event-driven execution stops after layer 4. Since each layer spreads the changes, the input of layer 5 has too many changes on average. The images at the bottom of Fig.~\ref{fig:network} show this for one event image. After layer 4, almost every pixel has changed, so layers 5 to 13 and the head run dense.

Event-driven kernels do not always save time. The more pixels a layer has to process, the longer its event-driven kernel takes. At some share of pixels, it becomes as slow as the dense kernel. We call this share the break-even point, and we measured it on the board for each layer. Layer 1 lies at 44\% active pixels. For layer 2, it lies at 76\% changed pixels. Layers 3 and 4 have no break-even point: even when every input pixel is changed, their delta kernels are no slower than the dense kernels\footnote{The main reason is that input of these layers is stored in external SDRAM, and the default dense implementation (output-stationary) reads the input more repeatedly while delta firmware reads the input only once.}. The test images stay far below these points. The busiest of the 31,782 test images had 20\% active pixels, and only 2 images had more than 76\% changed pixels at the input of layer 2. For such an image, our firmware runs layer 2 with its dense kernel.

In the case of delta layers, \emph{trained thresholds} decide what counts as a change. With a threshold $T$, an input pixel counts as changed only if one of its channels differs by more than $T$ int8 steps from its value for the empty image. There is one threshold per layer for layers 2, 3, and 4. The thresholds are trained together with the weights. During training, every pixel below the threshold is replaced by its value for the empty image. The loss is
\begin{equation}
L = L_{\mathrm{det}} + \lambda \sum_{l=2}^{4} s_{l}\,t_{l},
\label{eq:loss}
\end{equation}
where $L_{\mathrm{det}}$ is the detection loss, $s_{l}$ is the share of changed pixels at the input of layer $l$, and $t_{l}$ is the time of layer $l$ on the board per changed pixel. The second term is the expected board time of the changed pixels. Training starts from the fine-tuned network and runs for up to 12 epochs with early stopping. The epoch with the best validation result is kept. With thresholds, the output differs from the dense baseline, so we measured the accuracy of each network. When the threshold is zero, the kernel is called the \emph{exact kernel} because its output is the same as that of the dense layers, bit for bit.

\subsection{Time and Energy Measurement Method}
\label{sec:method}

\begin{figure}[t]
\centering
\includegraphics[width=\columnwidth]{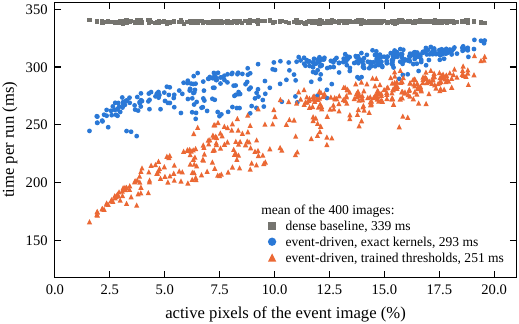}
\caption{Time per run against the share of active pixels of the event image, for the 400 images of the timing sample at 160\,px with the float head. Each mark is one image. The legend gives the mean of each configuration.}
\label{fig:activity}
\end{figure}

\begin{figure*}[t]
\centering
\includegraphics[width=\textwidth]{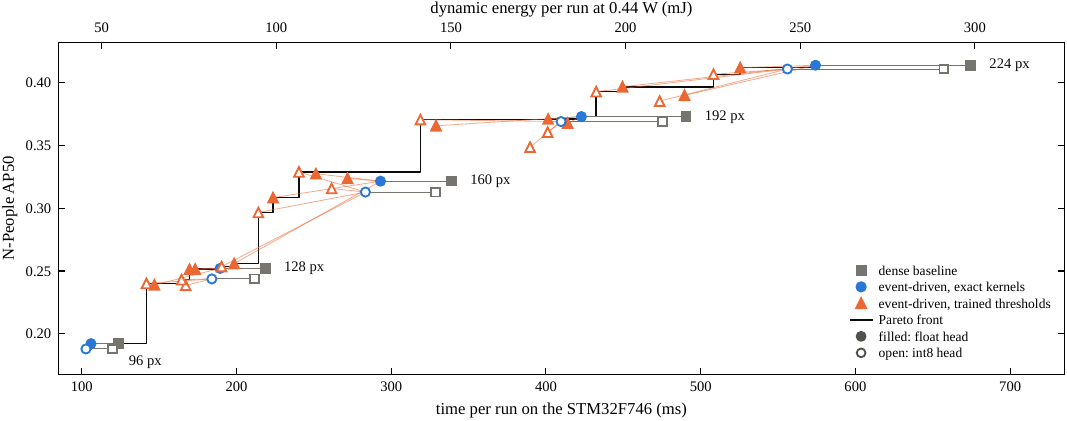}
\caption{N-People AP50 against the time per run (bottom axis) and the dynamic energy per run at the mean dynamic power of 0.44\,W (top axis), for input sizes from 96 to 224\,px. A gray line joins each dense point to the point of the same network with the exact kernels, which has the same accuracy. A thin orange line joins each network with thresholds to the network without thresholds of the same size and head. The black line is the Pareto front: no other point is both faster and more accurate than a point on it.}
\label{fig:pareto}
\end{figure*}

We timed every layer on the board with the cycle counter of the core, which runs at 216\,MHz. The \emph{timing sample} contains 100 random images from each of the 4 test sets, for a total of 400 images, drawn once with a fixed seed. It covers 2 to 20\% active pixels. Each image is loaded into the board's memory, and the network runs on it. Every configuration is timed on the same 400 images. The time and the accuracy of a configuration therefore come from the same test sets, and each test set counts equally in both.

We use 3 terms for the results. A \emph{run} is one execution of the network on one event image, and the time per run is the mean over the timing sample. The \emph{update period} is the time from one result on the display to the next in the live system. The \emph{dynamic energy} per run is the time per run multiplied by the dynamic power.

We measured the power of the whole board with a Nordic PPK2. It supplied the board with 5\,V and recorded its current. Only the debugger on the board had its own supply. A bench firmware ran each network on 40 images of the timing sample, 10 from each test set. It did this 3 times, and the core slept for 4\,s before and after each pass. The \emph{dynamic power} is the power of the board while the network runs minus its power while the core sleeps. It is the extra power that the whole board needs to run the network. Most of it goes to the processor and its memories, because the sensor and the display do the same in both states. For every network, the dynamic energy of the 3 passes differed by less than 1\%. From the datasheet, we estimated the power of the processor at 0.50\,W while running and 0.26\,W while sleeping, at 3.3\,V. The board derives its 3.3\,V from the 5\,V supply via a linear regulator, so this difference dissipates 0.37\,W at the board's input. The update period and the share of time the core sleeps come from the firmware log.

\section{Results}
\label{sec:results}

Unless stated otherwise, the results are for an input of 160$\times$160 pixels (160\,px) and the float head, as the mean over the timing sample.

\subsection{Where the Time Goes}
\label{sec:where}

Fig.~\ref{fig:layers} shows the time of each layer for 3 configurations. The dense baseline took 339\,ms per run. As shown in the top bar, layers 1 to 4 took 60\% of this time.

With the event-driven exact kernels, a run took 293\,ms, which is 14\% less than the dense baseline. Layer 1 became 2.8 times faster, and layer 2 became 1.4 times faster. Layers 3 and 4 gained only 4\,ms together, because most of their input pixels had changed. On average, 11\% of the pixels of an event image were active, and 45\%, 81\% and 97\% of the pixels had changed at the inputs of layers 2, 3 and 4. Layers 5 to 13 and the head ran dense and took the same time as before. For all 400 images in the timing sample, the network's output with the exact kernels was identical to that of the dense baseline.

With trained thresholds, a run took 251\,ms, which is 26\% less than the dense baseline. The bottom bar of Fig.~\ref{fig:layers} shows the network that was trained with $\lambda = 0.01$. Its thresholds were 35, 22 and 21 int8 steps at the inputs of layers 2, 3 and 4. They lowered the shares of changed pixels at these inputs to 36\%, 42\% and 56\%. As a result, layers 3 and 4 took 31 and 32\,ms. Section~\ref{sec:pareto} shows that this network was as accurate as the dense baseline.

\subsection{Benefit of sparsity}
\label{sec:follows}

Fig.~\ref{fig:activity} shows the time of a run for every image of the timing sample. The dense baseline took the same time for every image, 337 to 341\,ms. With event-driven execution, the time grew with the share of active pixels. It went from 240 to 323\,ms with the exact kernels (correlation 0.89) and from 166 to 310\,ms with trained thresholds (correlation 0.94). 

We measured the bounds with synthetic images of randomly placed events. For an image with no active pixels, a run took 343\,ms with the dense baseline, 148\,ms with the exact kernels, and 144\,ms with trained thresholds. For an image with every pixel active, it took 340, 360 and 363\,ms. In this worst case, event-driven execution was 6\% slower than the dense baseline with the exact kernels and 7\% slower with trained thresholds.

Real scenes have fewer active pixels than the replays, so they run faster. We took 400 random images from the room recordings (real scenes, without using a monitor), with 5\% active pixels in the median. A run took 259\,ms with the exact kernels and 201\,ms with trained thresholds, against 341\,ms for the dense baseline on the same images. In dynamic energy, this is 116 and 89\,mJ, compared to 147\,mJ.

\subsection{Accuracy Against Time and Energy}
\label{sec:pareto}

Fig.~\ref{fig:pareto} shows N-People AP50 against the time per run for all configurations. The top axis shows the dynamic energy (for the whole system) per run, using the mean dynamic power across all points, 0.44\,W. The dynamic power of each point was within 4\% of this mean. The figure has networks for 5 input sizes from 96 to 224\,px, each with the int8 head and with the float head.

The input size had the largest effect. With the float head and the exact kernels, N-People AP50 went from 0.192 in 106\,ms at 96\,px to 0.414 in 574\,ms at 224\,px. At 160\,px, the size of the demonstrator, it was 0.322 in 293\,ms. With the exact kernels, a run took 13\% to 15\% less time than the dense baseline for all sizes, yielding the same output. The float head cost 3 to 18\,ms per run and gained 0.003 to 0.009 AP50.

\begin{table*}[t]
\centering\footnotesize
\caption{Our system next to 7 published systems. The numbers for the other systems come from their publications, and each accuracy is based on the authors' data.}
\label{tab:compare}
\setlength{\tabcolsep}{2.5pt}
\begin{tabular}{@{}>{\raggedright\arraybackslash}p{64pt}>{\raggedright\arraybackslash}p{56pt}>{\raggedright\arraybackslash}p{72pt}>{\raggedright\arraybackslash}p{76pt}>{\raggedright\arraybackslash}p{80pt}>{\raggedright\arraybackslash}p{30pt}>{\raggedright\arraybackslash}p{50pt}>{\raggedright\arraybackslash}p{52pt}@{}}
\toprule
System & Input & Processor & Task and data & Network & Time per run (ms) & Power, energy & Accuracy \\
\midrule
This work & GenX320 events, 320$\times$320 & STM32F746, Cortex-M7, 216\,MHz & Person detection (N-People) & YOLO-LC v1, 283\,k parameters, 160$\times$160, int8 with float head & 293$^{m}$ & Dynamic: 0.45\,W$^{m}$, 131\,mJ$^{m}$ & N-People AP50 0.32 \\
\addlinespace
TinyissimoYOLO \cite{moosmann2023tinyissimo} & RGB images & STM32H7A3, Cortex-M7, 192\,MHz & Detection of person, chair and car (Pascal VOC subset) & 398\,k parameters, 88$\times$88, int8 & 359$^{m}$ & 116\,mW$^{d}$, 41.8\,mJ$^{m}$ & mAP 0.585 \\
\addlinespace
$\mu$YOLO \cite{deutel2024microyolo} & RGB images & OpenMV H7, Cortex-M7, 480\,MHz & Person detection (COCO subset) & 706\,KB of flash, 128$\times$128, int8 & 287$^{d}$ & n.r. & mAP50 0.277 \\
\addlinespace
YOLO-LC v1 by ST \cite{st_modelzoo} & RGB images & STM32H747, Cortex-M7, 400\,MHz & Person detection (COCO) & 277\,KiB of weights, 192$\times$192, int8 & 179$^{m}$ & n.r. & AP50 0.347 \\
\addlinespace
Bisulco et al. \cite{bisulco2020nearchip} & Events, 480$\times$320 & FPGA filter and STM32F429, Cortex-M4, 180\,MHz & Person presence, yes or no (own recordings) & Binary CNN, 18.76\,KB of parameters, 2$\times$60$\times$40 & 450$^{m}$ & n.r. & F1 0.83 \\
\addlinespace
Speck \cite{caccavella2024face} & Recorded events, 128$\times$128 & SynSense Speck, spiking processor & Face detection (N-Caltech101) & Spiking CNN, 128$\times$128, 8-bit & n.r. & 19.4\,mW$^{m}$ & mAP50 0.622 \\
\addlinespace
SENECA \cite{xu2024seneca} & Recorded events, 50\,ms histograms & SENECA, 7 cores$^{d}$, simulated & Detection of car, two-wheeler and pedestrian (1\,Mpx) & Tiny YOLO, 288\,k parameters, 320$\times$192, 8-bit & 195$^{e}$ & 2.4\,mJ$^{e}$ & COCO mAP 0.16 \\
\addlinespace
Loihi~2 \cite{gamage2026loihi2} & Recorded events, 100\,ms histograms & Intel Loihi~2, 1 chip & Detection of car and pedestrian (Gen1) & Spiking network, 4.78\,M parameters, 256$\times$192, 8-bit & 11.4$^{m}$ & 16.5\,mJ$^{m}$ & mAP50 0.40 \\
\bottomrule
\end{tabular}
\\[3pt]
\parbox{0.97\textwidth}{\footnotesize $^{m}$\,measured by the authors. $^{e}$\,estimated or simulated by the authors. $^{d}$\,derived by us from numbers in the source, for $\mu$YOLO from its frame rate. n.r.: not reported. All accuracies are on a scale from 0 to 1. The numbers of YOLO-LC v1 by ST are from release 4.1.0 of its model zoo.}
\end{table*}

Trained thresholds saved more time. At 160\,px, the network with $\lambda = 0.01$ reached 0.328 in 251\,ms, against 0.322 in 339\,ms for the dense baseline. This is 26\% less time at the same accuracy. The network with $\lambda = 0.03$ reached 0.309 in 224\,ms, which is 34\% less time for 0.013 less AP50. With $\lambda = 0.1$, the accuracy fell to 0.256. With $\lambda = 0.3$, it collapsed to 0.112, and this network is not in Fig.~\ref{fig:pareto}.

The other sizes behaved in the same way. At every size from 128 to 224\,px, a network with thresholds took 22\% to 33\% less time than the dense baseline, with an AP50 within 0.01 of it. For example, the 192\,px network with $\lambda = 0.03$ reached 0.366 in 329\,ms, against 0.373 in 491\,ms for the dense baseline.

Every point in Fig.~\ref{fig:pareto} is one training run in 2 steps. First, we fine-tuned the network for 40 epochs. Then we trained this network for 12 more epochs: without thresholds for the dense baseline and the exact kernels, and with thresholds for the other points. In both steps, we kept the epoch with the lowest validation loss. With thresholds, the loss included the time term. The test sets were used neither for training nor for choosing an epoch.

\begin{figure}[t]
\centering
\includegraphics[width=\columnwidth]{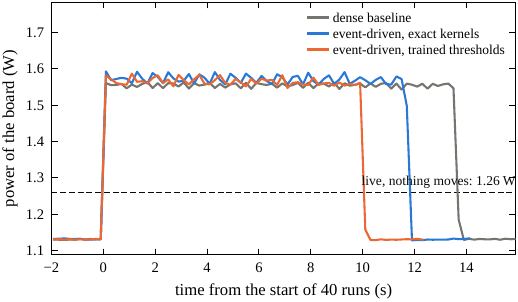}
\caption{Power of the whole board during 40 runs at 160\,px with the float head, as means over 200\,ms. Before and after the runs, the core sleeps. The dashed line is the live system when nothing moves, from the same measurement. The backlight of the display was off.}
\label{fig:power}
\end{figure}

Fig.~\ref{fig:power} shows the power of the board during 40 runs at 160\,px. The event-driven kernels required about the same amount of power as the dense baseline, but for less time. At 160\,px, a run used 146\,mJ with the dense baseline, 131\,mJ with the exact kernels and 111\,mJ with trained thresholds ($\lambda = 0.01$). Over all configurations of Fig.~\ref{fig:pareto}, it went from 46 to 295\,mJ.

\subsection{The Final Demonstrator}
\label{sec:demo}

The demonstrator runs the 160\,px network with the float head and the exact kernels. Live, in a scene with little motion, the update period was 282\,ms in the median of 330 updates, which is 3.5 updates per second. The network took 270\,ms of it. In the median, a result was displayed 325\,ms after its 50\,ms event window opened. The firmware uses 666\,KB of the 1\,MB flash, 306\,KB of the 320\,KB SRAM and 4.8\,MB of the 8\,MB SDRAM. The network uses 0.9\,MB of the SDRAM, and the buffer of the recorder takes most of the rest.

When nothing moved, the sleeping core lowered the power. We measured the power of the whole board in the live system. The backlight of the display was off, and it alone needs 0.43\,W. The sensor looked at a still white screen. The board drew 1.65\,W when the network ran all the time. With the motion gate and the activity map of the sensor, it drew 1.26\,W, and the core slept 84\% of the time.

\subsection{Comparison with Related Systems}
\label{sec:compare}

Table~\ref{tab:compare} places our system next to 7 published systems. The first 3 run a detector on a Cortex-M7 with RGB images, and the other 4 process events.

The tasks, the data, and the measurement conditions differ from row to row. The table therefore places our system and does not rank the systems. The accuracy numbers come from different tasks and data, and the power and energy numbers cover different things. Within these limits, the table shows where our system stands. Its time per run lies between those of the other detectors on a Cortex-M7. ST reports 179\,ms for the same network before fine-tuning, at 192$\times$192 pixels on a 400\,MHz Cortex-M7 with its own runtime. SENECA and Loihi~2 need less energy per run than the microcontrollers.

\section{Discussion and Conclusion}
\label{sec:discussion}

We built a live-person detector using a GenX320 event camera and a Cortex-M7 microcontroller. The demonstrator updates its result 3.5 times per second. When nothing moves, the sensor counts the events itself and wakes the system. We recorded the N-People dataset by replaying annotated videos on a monitor in front of the sensor, and we measured accuracy as a single metric, N-People AP50.

We showed that a microcontroller can use the sparsity of the event image. In event-driven execution, the first 4 layers compute only where the image changed. With the exact kernels, the output remained the same, and a run took 14\% less time. With trained thresholds, a run took 26\% less time while maintaining the same accuracy. No point on the Pareto front of accuracy against time was a dense configuration. The gain is bounded by the layers that run dense. Layers 5 to 13 and the head took 136\,ms in the dense baseline, and a run on an image with no active pixels still took 148\,ms.

\bibliographystyle{IEEEtran}
\bibliography{refs}
\end{document}